\documentclass[pdflatex,sn-mathphys-num]{sn-jnl}

\usepackage{graphicx}%
\usepackage{multirow}%
\usepackage{amsmath,amssymb,amsfonts}%
\usepackage{amsthm}%
\usepackage{mathrsfs}%
\usepackage[title]{appendix}%
\usepackage{xcolor}%
\usepackage{textcomp}%
\usepackage{manyfoot}%
\usepackage{booktabs}%
\usepackage{algorithm}%
\usepackage{algorithmicx}%
\usepackage{algpseudocode}%
\usepackage{listings}%

\usepackage{longtable,array,calc}%
\usepackage{tabularx}%
\usepackage{adjustbox}%
\graphicspath{ {./}{./figures/} } 

\begin{document}

\title[Task-Aware Embedding Sanitization]{Task-Aware Embedding Sanitization for Utility Preservation and Reduced Record Linkage}

\author*[1]{\fnm{Dimitrios P.} \sur{Panagoulias}}\email{panagoulias\_d@unipi.gr}

\author[2]{\fnm{Evangelia-Aikaterini} \sur{Tsichrintzi}}\email{evina@noetiv.com}

\author[1]{\fnm{Stamatios} \sur{Theocharis}}\email{stheohar@unipi.gr}

\author[1]{\fnm{Evangelos} \sur{Sakkopoulos}}\email{sakkopul@unipi.gr}

\author[3]{\fnm{Ioannis} \sur{Bargiotas}}\email{ioannis.bargiotas@inria.fr}

\affil*[1]{\orgdiv{Department of Informatics}, \orgname{University of Piraeus}, \orgaddress{\city{Piraeus}, \postcode{185 34}, \country{Greece}}}

\affil[2]{\orgdiv{Department of Research and Development}, \orgname{Noetiv PC}, \orgaddress{\city{Athens}, \postcode{106 71}, \country{Greece}}}

\affil[3]{\orgdiv{CIAMS}, \orgname{Inria, Université Paris-Saclay}, \orgaddress{\city{Gif-sur-Yvette}, \postcode{91190}, \country{France}}}

\abstract{Sharing embeddings can support downstream analysis while exposing the records from which the embeddings were derived. We propose an end-to-end framework that encodes records, sanitizes embeddings via adversarial projection with optional noise and neighbor smoothing, and selects release settings that meet utility targets while minimizing residual linkage. In movie recommendation, the full configuration reduced ridge-aligned linkage by 99.85\% while retaining an NDCG@3 of 0.732367. In the chest radiography study, the full configuration reduced aligned linkage from 1,000 raw matches to 0--6 without auxiliary attributes and 2--12 when age group was known. It retained 99.84--100\% balanced accuracy for the supplied Cardiomegaly label, compared with 54.47--55.49\% for the fixed Gaussian-only setting.}


\maketitle

\section{Introduction}\label{sec:intro}

A hospital may wish to share learned record embeddings with a research partner to study a clinical observation such as Cardiomegaly while keeping source records and patient identifiers internal. However, embeddings are designed so that records with similar content map to nearby vectors---a property that makes them effective for retrieval, recommendation, and classification, yet also introduces a privacy vulnerability. A recipient with access to reference records can compare their embeddings against released vectors to identify matches, and knowing even a single auxiliary attribute such as age group can further narrow the search. Even a basic similarity search over released vectors therefore constitutes a first level of record linkage. High-dimensional or sparse records are particularly susceptible to re-identification when an attacker holds modest auxiliary information or access to external databases~\cite{narayanan2008robust}. Moreover, learned representations frequently encode information beyond what the downstream task requires, making them vulnerable to unintended inference and reconstruction; recent work has shown that dense embeddings should not be treated as irreversible encodings, as substantial portions of the original source text can be recovered from them~\cite{morris-etal-2023-text}.

Existing defenses address only parts of this problem. Differential privacy adds noise calibrated to how much a single record can alter the released output~\cite{dwork2006calibrating}. When each record's individual embedding is released, however, a single record determines its entire vector, so achieving strong formal guarantees typically requires large noise magnitudes that degrade the geometric similarity structure and downstream task utility. Adversarial representation learning offers a task-aware alternative by suppressing the predictability of selected sensitive attributes while preserving task-relevant signal~\cite{edwards2016censoring}. Yet fooling a specific training adversary does not guarantee protection against unseen attackers: post-hoc classifiers trained after sanitization can still recover attributes that the training adversary failed to predict~\cite{elazar-goldberg-2018-adversarial}.

While prior work has largely focused on whether sensitive attributes can be inferred, less attention has been paid to residual \emph{record linkage} after sanitization. In particular, two practical gaps remain: how many released embeddings can still be matched to their source records once the required task signal is preserved---especially when an attacker obtains paired reference records or auxiliary attributes from external sources---and how practitioners can systematically select sanitization settings (such as noise and smoothing levels) that satisfy a specified utility requirement while minimizing linkage risk prior to release.

In this study, we address two research questions:
\begin{enumerate}
    \item Can a sanitization configuration be systematically selected so that released embeddings meet a desired utility requirement for the intended downstream task?
    \item Under the selected settings, what is the resulting utility--linkage trade-off, and how does residual record linkage change as an attacker gains access to paired reference records or auxiliary attributes?
\end{enumerate}

To answer these questions, we propose an end-to-end framework that encodes records, sanitizes embeddings via adversarial projection with optional Gaussian perturbation and semantic neighbor smoothing, and guides release decisions by filtering configurations that meet task-utility requirements and ranking them by residual record linkage. We evaluate the framework across three datasets spanning recommendation and clinical imaging domains (Table~\ref{tab:study-datasets}; detailed in Section~\ref{sec:methods}), comparing raw embeddings against Gaussian perturbation alone, adversarial projection alone, and the combined pipeline. Overall, our findings show that utility-constrained, task-aware sanitization substantially reduces record linkage across attack scenarios while preserving far more downstream utility than perturbation alone.

The main contributions of this paper are as follows:
\begin{enumerate}
    \item \textbf{End-to-end sanitization framework:} A modular pipeline that encodes records and sanitizes embeddings through adversarial projection, optionally combined with Gaussian perturbation and semantic neighbor smoothing, to suppress record linkage while retaining task-relevant signal.
    \item \textbf{Utility-constrained selection rule:} A release-decision mechanism that filters candidate sanitization configurations by task-utility requirements and ranks qualifying settings by their worst-case residual linkage (measured as worst-case linkage advantage over chance).
    \item \textbf{Progressive linkage evaluation protocol:} An empirical assessment framework that benchmarks sanitized embeddings against raw baselines across escalating attacker capabilities, including unaligned similarity matching, aligned linkage with paired reference records, and attacks aided by auxiliary attributes.
    \item \textbf{Multi-domain empirical benchmark:} A comparative study across three datasets evaluating raw embeddings, Gaussian perturbation alone, adversarial projection alone, and the full combined configuration, including an analysis of how utility qualification depends on training set size.
\end{enumerate}

\section{Related Work}\label{sec:related-work}

\subsection{Disclosure control and synthetic data}

Removing direct identifiers leaves records vulnerable to linkage through combinations of quasi-identifiers. Samarati's formulation of \(k\)-anonymity requires each released record to share its quasi-identifier values with at least \(k-1\) other records, typically through generalization or suppression~\cite{samarati2001protecting,samarati1998kanon,sweeney2002kanon}. The \(\ell\)-diversity and \(t\)-closeness models add constraints on the diversity and distribution of sensitive values within equivalence classes~\cite{machanavajjhala2007ldiversity,li2007tcloseness,krasadakis2024end}. Linkage risk also depends on the information available to the recipient. For example, Narayanan and Shmatikov demonstrated that auxiliary ratings could be used to link sparse Netflix Prize records~\cite{narayanan2008robust}.

Synthetic data releases generated records. Early methods used multiple imputation for fully or partially synthetic microdata~\cite{rubin1993sdl,little1993masked,raghunathan2003mi,reiter2005releasing}. Recent approaches include conditional generative models, diffusion models, and language models for tabular data~\cite{xu2019ctgan,kotelnikov2023tabddpm,borisov2023great,panagoulias2026evidence,panagoulias2026embedding,panagoulias2026privacy}. Differential privacy bounds how much a randomized mechanism's output distribution can change between neighboring datasets. It has been applied to synthesis through noisy marginals and private neural training~\cite{dwork2006calibrating,dwork2014algorithmic,mckenna2021winning,mckenna2022aim,abadi2016dpsgd,jordon2019pategan,krasadakis2024survey}. Empirical audits show that realistic samples and favorable similarity scores can coexist with disclosure risk~\cite{stadler2022groundhog,ganev2025inadequacy}. Anonymeter and TAPAS assess this risk through explicit attacks~\cite{giomi2023anonymeter,houssiau2022tapas}, a principle that also applies to the release of transformed embeddings.

\subsection{Embedding sanitization and representation leakage}

Adversarial representation learning aims to retain information for a downstream task while reducing the predictability of selected attributes~\cite{edwards2016censoring,madras2018laftr}. Related applications include suppressing speaker identity in voice representations and biometric cues in motion representations~\cite{wang2024asynchronousvoiceanonymizationusing,carr2024adversaryguided}. Other approaches apply differential privacy to spherical text representations or align embedding spaces to protect queries during vector retrieval~\cite{zhan2024privacy,he2025transformbeforequery}.

Hidden text representations can reveal private attributes, and independent classifiers can recover demographic information even when the adversary used during training performs poorly~\cite{coavoux-etal-2018-privacy,elazar-goldberg-2018-adversarial,krasadakis2023graph}. This motivates assessing released embeddings with models fitted independently of the sanitizer. Attribute inference predicts a sensitive characteristic, membership inference estimates whether a record participated in training, and embedding inversion attempts to recover source content~\cite{shokri2017membership,morris-etal-2023-text}. Record linkage asks whether a released embedding can be matched to a reference record. A match can succeed through similarity or alignment between representation spaces even when the source content cannot be reconstructed.

For embedding release, the practical question is which sanitization setting retains the required task signal while limiting linkage under the information available to the attacker. We compare adversarial projection, Gaussian perturbation, and semantic neighbor smoothing, then use a utility-constrained linkage score to rank qualifying configurations across the evaluated attacks and disclosure scenarios. This ranking and the held-out evaluation inform the release decision.

\section{Methods}\label{sec:methods}

\begin{figure}[htbp]
    \centering
    \includegraphics[width=1\linewidth]{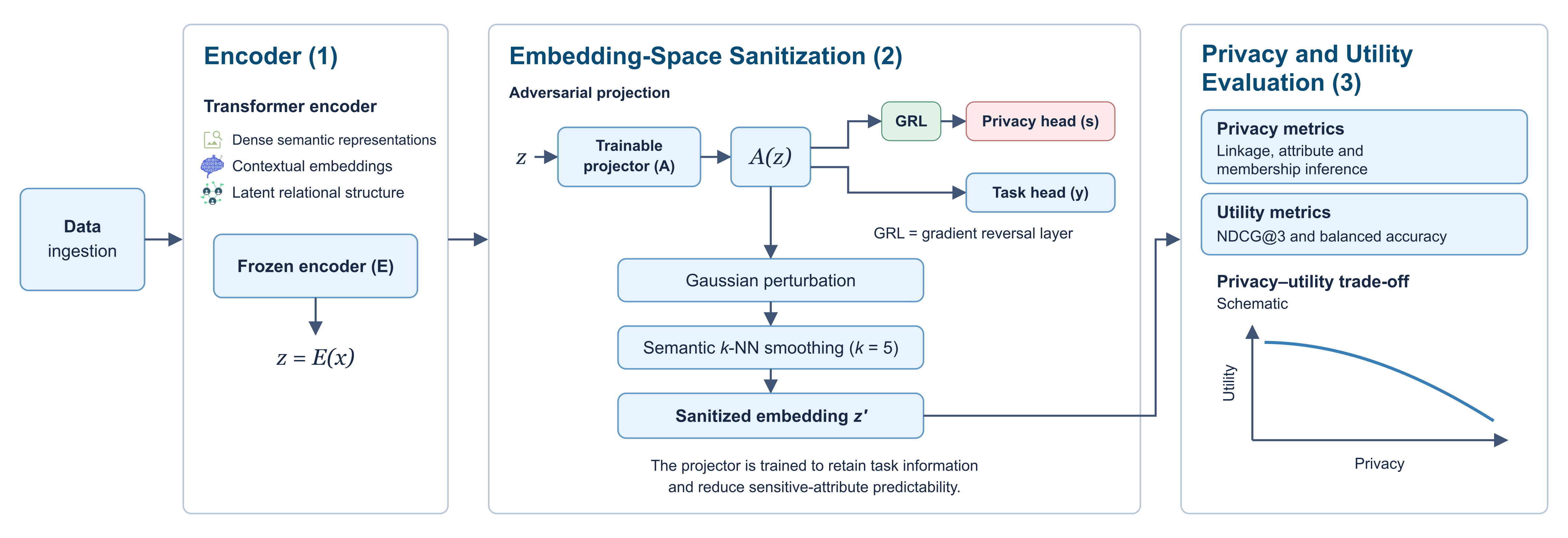}
    \caption{Overview of the embedding-space sanitization framework. (1) A frozen transformer encoder maps each input $x$ to an embedding $z=E(x)$. (2) A trainable projector $A$ preserves task-relevant information through a task head and reduces sensitive-attribute predictability through a privacy head connected by a gradient reversal layer (GRL). Gaussian perturbation followed by semantic $k$-nearest-neighbor smoothing ($k=5$) produces the sanitized embedding $z'$. (3) Privacy is evaluated using record linkage, sensitive-attribute inference, and membership inference. Utility is measured using NDCG@3 for recommendation, balanced accuracy and ROC AUC for CardioLens, and accuracy and macro F1 for HealthLens. The privacy--utility curve is schematic.}
    \label{fig:sanitization}
\end{figure}

\subsection{Study design and datasets}

Table~\ref{tab:study-datasets} summarizes the three datasets and their task targets. We compare four embedding conditions within each dataset using its corresponding utility and privacy evaluation. Appendix~\ref{app:dataset-profiles} describes the source populations and demographic coverage, and Table~\ref{tab:sensitive-target-profiles} summarizes the sensitive targets.

\begin{table}[htbp]
\centering
\small
\caption{Datasets, task targets, and roles in the evaluation.}
\label{tab:study-datasets}
\begin{tabularx}{\linewidth}{@{}p{0.20\linewidth}XX@{}}
\toprule
Dataset and scale & Source and task target & Role in the evaluation \\
\midrule
MovieLens--Adult (300,000 interactions) &
MovieLens ratings and movie metadata~\cite{Harperetal2015,MovieLensWebsite} paired with synthetically assigned demographic profiles from the UCI Adult dataset~\cite{adult_2}. A rating of at least four defines the binary target used to rank sampled interactions. &
Recommendation ranking and record linkage in a gallery of 1,500 users. \\
\addlinespace
HealthLens (569 records) &
Measurements from the Wisconsin Diagnostic Breast Cancer dataset~\cite{breast_cancer_wisconsin_(diagnostic)_17} paired with synthetic patient and context attributes. The task is to classify tumor type from the serialized measurements. &
Exploratory medical experiment assessing task utility, direct linkage, and anchor-based membership inference. \\
\addlinespace
CardioLens (185,808 records from 64,062 patients) &
CheXpert chest radiograph records and VisualCheXbert observations~\cite{chexpertDataset}, linked to CheXmask anatomical annotations~\cite{chexmaskDataset2025,gaggion2024chexmask} and CheXpert demographic metadata~\cite{chexpertDemoData}. The task is to retain the supplied Cardiomegaly label. &
Cardiomegaly label retention and record linkage in a gallery of 1,000 patients. \\
\bottomrule
\end{tabularx}
\end{table}

Below, we detail the construction, partitioning, and sensitive-target definitions for each cohort; for a summary of dataset sources, task targets, and evaluation roles, see Table~\ref{tab:study-datasets}.

\textbf{MovieLens--Adult.} Demographic profiles from Adult were assigned synthetically to MovieLens users. The 300,000 interactions were partitioned by user into training (180,777 interactions from 65,584 users), test (59,908 interactions from 21,862 users), and nonmember (59,315 interactions from 21,862 users) sets. Stable record identifiers were used to check separation at the record and user levels. Age, income, and education bands defined a joint sensitive target with 43 groups, constructed using training support.

\textbf{HealthLens.} Tumor measurements were serialized as clinical-style text. The 569 records comprised 198 training, 86 test, and 285 nonmember records. Tumor class was the utility target. The sensitive target combined income, education, and work-hours bands from synthetic context, with low-support groups pooled. Membership was assessed using similarity to an anchor gallery, as described below.

\textbf{CardioLens.} We joined CheXpert radiograph records and their VisualCheXbert observations to annotation tables by normalized full image path, and demographic profiles by patient identifier. We retained records from the official training source with CheXmask annotation quality (RCA) of at least 0.7, a definite binary Cardiomegaly label, and available age and gender targets. Assigning records by patient hash kept all records for a patient in one partition. The training, test, and nonmember partitions comprised 112,063 records from 38,564 patients, 36,704 records from 12,761 patients, and 37,041 records from 12,737 patients, respectively. Reserving 7,712 training patients for validation left 30,852 for model fitting. A fixed hash ordering defined nested training sets of 1,000, 5,000, 10,000, and 30,852 patients, with the same validation and test cohorts at each size. The eight joint age--gender groups, including merged low-support groups, were defined on the full model-fitting cohort and held fixed across sizes.

\subsection{Embedding sanitization and ablation}

For record \(x\), a frozen encoder \(E\) produces
\begin{equation}
\label{eq:encoder-embedding}
z=E(x).
\end{equation}

We used Bio\_ClinicalBERT~\cite{alsentzer2019clinicalbert} for clinical-style records (HealthLens and CardioLens) and all-mpnet-base-v2~\cite{song2020mpnet,reimers2019sbert} for recommendation records (MovieLens--Adult); both encoders produce 768-dimensional vectors. A separately trained projector \(A\) transforms the frozen embeddings. The four conditions were raw embeddings, Gaussian perturbation alone, adversarial projection alone, and the full method, which applies Gaussian perturbation and semantic neighbor smoothing after projection. Gaussian perturbation followed by normalization is defined as
\begin{equation}
\label{eq:gaussian-perturbation}
G_\sigma(z)=\operatorname{normalize}(z+\varepsilon),\quad \varepsilon\sim\mathcal N(0,\sigma^2 I).
\end{equation}
The Gaussian-only condition used a fixed \(\sigma=0.08\). In the full method, the CardioLens follow-up searched over \(\sigma\in\{0.005,0.01,0.02\}\) using validation data, whereas Movielens-Adult and HealthLens both used a fixed \(\sigma=0.08\). The projector uses two linear layers with ReLU, dropout (\(p=0.1\)), a hidden width of 256, and an output dimension of 768, matching the input embedding dimension in the reported experiments. A task head and a sensitive-attribute head minimize cross-entropy for their respective targets. Gradient reversal multiplies the sensitive-attribute gradient passed to the projector by \(-\lambda\), with \(\lambda=0.8\). The projector is therefore trained to retain task information and make the sensitive group harder for the training head to predict. Independent models assess sensitive-attribute inference after training. Smoothing averages the five nearest reference embeddings by cosine similarity. In MovieLens--Adult and HealthLens, the output is the normalized mean of five noisy training references (selected from a pool of at most 50,000 records in MovieLens--Adult). In the 1,000-patient CardioLens evaluation, the output blends the perturbed projection with the neighbor mean,
\begin{equation}
\label{eq:clinical-neighbor-smoothing}
z_{\mathrm{full}}=\operatorname{normalize}\!\left((1-\alpha)G_\sigma(A(z))+\alpha\,\bar z_{\mathcal N_k}\right),
\end{equation}
where \(\bar z_{\mathcal N_k}\) is the mean of the selected reference embeddings. The reference pool contains at most 5,000 model-fitting patients, with one record per patient. A training record may serve as its own neighbor when it is transformed. The smoothing operation imposes no formal anonymity constraint. Projection alone and the full method share a fitted projector in MovieLens--Adult and the 1,000-patient CardioLens evaluation. This comparison measures the joint contribution of perturbation and smoothing. HealthLens fits a separate sanitizer for each condition, so its comparison also reflects training variability.

\subsection{Utility evaluation and configuration selection}

We fit a logistic regression model separately on the training representations for each condition and evaluate it on the corresponding held-out representations. The MovieLens input includes the rating used to derive the preference label, and the CardioLens input includes the supplied binary Cardiomegaly observation. Utility in these two datasets therefore measures retention of task information already present in the input. In HealthLens, utility measures classification of tumor class from serialized measurements.

In MovieLens--Adult, predicted preference probabilities rank each user's sampled test interactions. We report Precision@3, Recall@3, and NDCG@3. Precision@3 uses a denominator of three even when the candidate set is smaller. Recall and NDCG are zero for users with no relevant candidate. In the 1,000-patient CardioLens evaluation, utility is measured on up to 5,000 held-out patients using one record per patient. We report ROC AUC and balanced accuracy. For each classifier, the threshold that maximizes validation balanced accuracy is held fixed across test subgroups.

Figure~\ref{fig:sanitization} shows how encoding and sanitization feed into the evaluation. The four embedding conditions are compared on task utility and disclosure risk. The selection rule takes the candidate settings, utility metrics and thresholds, and linkage scenarios as inputs. These criteria can be specified for the intended task and release conditions. Utility defines which settings qualify, and the linkage score ranks those settings by residual risk. In the 1,000-patient CardioLens evaluation, eligibility and ranking use validation data. We report the measured utility and linkage of the selected setting on held-out patients to inform the release decision. For each training size and seed, CardioLens evaluates the full method at \(\sigma\in\{0.005,0.01,0.02\}\) and \(\alpha\in\{0.10,0.25\}\). A setting qualifies if validation ROC AUC and balanced accuracy each reach 0.90 and are within 0.01 below the corresponding raw score. For each qualifying setting \(\theta=(\sigma,\alpha)\), define the utility-constrained linkage score
\[
S(\theta)=\max_{(a,d)\in\mathcal{V}}
\max\!\left\{0,\frac{p_{\mathrm{observed}}(\theta,a,d)-p_{\mathrm{chance}}(d)}
{1-p_{\mathrm{chance}}(d)}\right\},
\]
where \(\mathcal{V}\) contains the validation scenarios for direct and ridge-aligned linkage, indexed by attack \(a\) and disclosure condition \(d\), with up to 2,000 training pairs for alignment. The chance match rate \(p_{\mathrm{chance}}(d)\) accounts for the candidates available under that disclosure condition (Eq.~\ref{eq:chance-and-advantage}). A score of zero means that observed linkage did not exceed chance in any evaluated validation scenario. We select the eligible setting with the lowest score. Ties favor higher validation AUC, then smaller \(\sigma\) and \(\alpha\). If no setting qualifies, the framework reports that none of the evaluated settings meets the utility requirements. The held-out robustness evaluation uses separately calibrated ridge and residual-MLP attacks. Gaussian-only and projection-only retain their fixed settings.

\subsection{Privacy evaluation}

\textbf{Record linkage.} Direct linkage matches a released embedding to the raw gallery record with the highest cosine similarity. Aligned linkage first learns a mapping from released to raw embeddings using paired training records. In MovieLens--Adult and the 1,000-patient CardioLens evaluation, each gallery contains one raw record per held-out user or patient, and the paired records used to fit alignment exclude gallery entities. HealthLens uses a training-record gallery. The MovieLens ridge attack uses a regularization parameter of 1. CardioLens uses separate validation and test galleries of 1,000 patients and pairing budgets of 100, 500, 2,000, and 5,000 training records. The two alignment families are ridge regression and a residual MLP that corrects the ridge reconstruction. We select attack hyperparameters by unfiltered validation linkage and check recoverability by applying each selected attack to raw representations, with a positive-control threshold of 95\% validation linkage.

In CardioLens we evaluate the full gallery and galleries filtered by either the query's Cardiomegaly label or age group. The disclosed attribute is assumed correct and is used only to filter candidates. For \(N\) queries, with \(C_i\) eligible candidates for query \(i\), the conditional chance match rate and normalized linkage advantage are
\begin{equation}
\label{eq:chance-and-advantage}
p_{\mathrm{chance}}=\frac{1}{N}\sum_{i=1}^N\frac{1}{C_i},\qquad
\mathrm{advantage}=\frac{p_{\mathrm{observed}}-p_{\mathrm{chance}}}{1-p_{\mathrm{chance}}}.
\end{equation}
We report match counts and rates relative to the conditional chance rate.

\textbf{Sensitive-attribute inference.} In MovieLens--Adult, logistic regression, random forest, MLP, and nearest-neighbor classifiers are fitted on labeled representations from training users and evaluated on separate users, one record per user. We measure accuracy, balanced accuracy, and lift over the training-majority baseline. In CardioLens, we compare a label-only predictor that estimates sensitive-group probabilities conditional on the supplied clinical label with additive smoothing of one, an embedding-only logistic regression, and a logistic regression using both inputs. We report classification accuracy.

\textbf{Membership inference.} MovieLens--Adult uses 4,940 member users and 4,940 disjoint nonmember users, with one record per user and matched counts by utility class. The attack score is the log probability assigned to the true utility label by the fitted utility classifier. We report ROC AUC, for which reversing the score gives \(1-\mathrm{AUC}\). HealthLens uses anchor similarity, which is sensitive to member self-similarity and cohort construction. The 1,000-patient CardioLens evaluation did not include membership testing.

\subsection{Statistical analysis and reproducibility}

In CardioLens, subgroup checks use subgroup-informed baselines alongside the overall majority and clinical-label-only baselines, marking subgroups with fewer than 30 patients as having insufficient support. The three seeds vary sanitizer optimization and perturbation on fixed cohorts, so their ranges describe variability across runs on the same population. We report linkage differences descriptively because paired per-query outcomes were unavailable for confidence intervals. Appendix~\ref{app:clinical-runs} gives configuration eligibility by training size and seed. Implementation settings are given in Appendix~\ref{app:implementation-details}.

\section{Results}\label{sec:results}

\subsection{MovieLens--Adult ablation}

The full framework reduced ridge-aligned record linkage by 99.85\%, from 1,346 to 2 matches in a 1,500-user gallery, while retaining the raw Precision@3, Recall@3, and NDCG@3 at the reported precision (Table~\ref{tab:results-movielens}). Adversarial projection alone retained the same ranking metrics and reduced ridge-aligned linkage to five matches, accounting for most of the reduction. The ranking of the two sanitization conditions depended on the linkage test: the full framework yielded fewer ridge-aligned matches (two versus five), while projection alone yielded fewer unaligned matches (one versus two). Random matching would yield approximately one match on average. These small differences are descriptive.

\begin{longtable}[]{@{}
  >{\raggedright\arraybackslash}p{(\linewidth - 12\tabcolsep) * \real{0.1111}}
  >{\raggedleft\arraybackslash}p{(\linewidth - 12\tabcolsep) * \real{0.1481}}
  >{\raggedleft\arraybackslash}p{(\linewidth - 12\tabcolsep) * \real{0.1481}}
  >{\raggedleft\arraybackslash}p{(\linewidth - 12\tabcolsep) * \real{0.1481}}
  >{\raggedleft\arraybackslash}p{(\linewidth - 12\tabcolsep) * \real{0.1481}}
  >{\raggedleft\arraybackslash}p{(\linewidth - 12\tabcolsep) * \real{0.1481}}
  >{\raggedleft\arraybackslash}p{(\linewidth - 12\tabcolsep) * \real{0.1481}}@{}}
\caption{MovieLens--Adult ablation. Linkage rates use a gallery of 1,500 users.}\label{tab:results-movielens}\\
\toprule\noalign{}
\begin{minipage}[b]{\linewidth}\raggedright
Condition
\end{minipage} & \begin{minipage}[b]{\linewidth}\raggedleft
Precision@3
\end{minipage} & \begin{minipage}[b]{\linewidth}\raggedleft
Recall@3
\end{minipage} & \begin{minipage}[b]{\linewidth}\raggedleft
NDCG@3
\end{minipage} & \begin{minipage}[b]{\linewidth}\raggedleft
Unaligned linkage
\end{minipage} & \begin{minipage}[b]{\linewidth}\raggedleft
Ridge-aligned linkage
\end{minipage} & \begin{minipage}[b]{\linewidth}\raggedleft
Membership loss AUC
\end{minipage} \\
\midrule\noalign{}
\endfirsthead
\toprule\noalign{}
\begin{minipage}[b]{\linewidth}\raggedright
Condition
\end{minipage} & \begin{minipage}[b]{\linewidth}\raggedleft
Precision@3
\end{minipage} & \begin{minipage}[b]{\linewidth}\raggedleft
Recall@3
\end{minipage} & \begin{minipage}[b]{\linewidth}\raggedleft
NDCG@3
\end{minipage} & \begin{minipage}[b]{\linewidth}\raggedleft
Unaligned linkage
\end{minipage} & \begin{minipage}[b]{\linewidth}\raggedleft
Ridge-aligned linkage
\end{minipage} & \begin{minipage}[b]{\linewidth}\raggedleft
Membership loss AUC
\end{minipage} \\
\midrule\noalign{}
\endhead
\botrule\noalign{}
\endlastfoot
Raw & 0.39 & 0.70 & 0.73 & 89.47\% & 89.73\% & 0.49 \\
Gaussian only & 0.38 & 0.69 & 0.70 & 64.20\% & 3.20\% & 0.49 \\
Adversarial only & 0.39 & 0.70 & 0.73 & 0.07\% & 0.33\% & 0.50 \\
Full framework & 0.39 & 0.70 & 0.73 & 0.13\% & 0.13\% & 0.44 \\
\end{longtable}

Sensitive-attribute inference accuracy for the full method ranged from 4.86\% to 7.28\%, below the 7.88\% training-majority baseline evaluated on test users. Attackers on raw embeddings also fell below that baseline, limiting evidence of sensitive information removal. The loss-based membership evaluation used 4,940 users per cohort. The full method yielded an AUC of 0.44 (0.56 with the score direction reversed), compared with 0.49 for raw embeddings. The observed full-method score was farther from chance, so this test provided no evidence of improved membership privacy.

\subsection{CardioLens selection and held-out evaluation}

Validation eligibility increased with the number of training patients, from 0/3 seeds at 1,000 patients to 3/3 at 10,000 and 30,852 (Table~\ref{tab:results-cardiolens-eligibility}). Across the eight qualifying runs, test ROC AUC was 1.000 and mean balanced accuracy for retaining the supplied Cardiomegaly label was 99.95\%. Appendix~\ref{app:clinical-runs} reports the individual seed results and the selected settings with their validation linkage scores.

\begin{longtable}[]{@{}
  >{\raggedright\arraybackslash}p{(\linewidth - 4\tabcolsep) * \real{0.2727}}
  >{\raggedleft\arraybackslash}p{(\linewidth - 4\tabcolsep) * \real{0.3636}}
  >{\raggedleft\arraybackslash}p{(\linewidth - 4\tabcolsep) * \real{0.3636}}@{}}
\caption{CardioLens validation eligibility and held-out balanced accuracy by training size. Eligibility counts indicate how many seeds yielded at least one full-method setting that met the validation utility requirements.}\label{tab:results-cardiolens-eligibility}\\
\toprule\noalign{}
\begin{minipage}[b]{\linewidth}\raggedright
Training patients
\end{minipage} & \begin{minipage}[b]{\linewidth}\raggedleft
Seeds with an eligible setting
\end{minipage} & \begin{minipage}[b]{\linewidth}\raggedleft
Full-framework test balanced accuracy
\end{minipage} \\
\midrule\noalign{}
\endfirsthead
\toprule\noalign{}
\begin{minipage}[b]{\linewidth}\raggedright
Training patients
\end{minipage} & \begin{minipage}[b]{\linewidth}\raggedleft
Seeds with an eligible setting
\end{minipage} & \begin{minipage}[b]{\linewidth}\raggedleft
Full-framework test balanced accuracy
\end{minipage} \\
\midrule\noalign{}
\endhead
\botrule\noalign{}
\endlastfoot
1,000 & 0/3 & No eligible configuration \\
5,000 & 2/3 & 99.96--99.98\% in eligible runs \\
10,000 & 3/3 & 99.91--99.96\% \\
30,852 & 3/3 & 99.84--100\% \\
\end{longtable}

At 30,852 training patients, the selected full-method settings retained 99.84--100\% balanced accuracy (Table~\ref{tab:results-cardiolens-ablation}). Gaussian perturbation alone reduced linkage but yielded 54.47--55.49\% test balanced accuracy. Projection alone retained 99.89--100\%, and adding perturbation and smoothing had different effects on linkage across scenarios.

\begin{longtable}[]{@{}
  >{\raggedright\arraybackslash}p{(\linewidth - 8\tabcolsep) * \real{0.1579}}
  >{\raggedleft\arraybackslash}p{(\linewidth - 8\tabcolsep) * \real{0.2105}}
  >{\raggedleft\arraybackslash}p{(\linewidth - 8\tabcolsep) * \real{0.2105}}
  >{\raggedleft\arraybackslash}p{(\linewidth - 8\tabcolsep) * \real{0.2105}}
  >{\raggedleft\arraybackslash}p{(\linewidth - 8\tabcolsep) * \real{0.2105}}@{}}
\caption{CardioLens ablation at 30,852 training patients. Linkage rates use a gallery of 1,000 patients. Ranges span seeds and, for linkage, calibrated ridge and residual-MLP attacks and pairing budgets.}\label{tab:results-cardiolens-ablation}\\
\toprule\noalign{}
\begin{minipage}[b]{\linewidth}\raggedright
Condition
\end{minipage} & \begin{minipage}[b]{\linewidth}\raggedleft
Test AUC
\end{minipage} & \begin{minipage}[b]{\linewidth}\raggedleft
Test balanced accuracy
\end{minipage} & \begin{minipage}[b]{\linewidth}\raggedleft
Aligned linkage: no known attributes
\end{minipage} & \begin{minipage}[b]{\linewidth}\raggedleft
Aligned linkage: known age group
\end{minipage} \\
\midrule\noalign{}
\endfirsthead
\toprule\noalign{}
\begin{minipage}[b]{\linewidth}\raggedright
Condition
\end{minipage} & \begin{minipage}[b]{\linewidth}\raggedleft
Test AUC
\end{minipage} & \begin{minipage}[b]{\linewidth}\raggedleft
Test balanced accuracy
\end{minipage} & \begin{minipage}[b]{\linewidth}\raggedleft
Aligned linkage: no known attributes
\end{minipage} & \begin{minipage}[b]{\linewidth}\raggedleft
Aligned linkage: known age group
\end{minipage} \\
\midrule\noalign{}
\endhead
\botrule\noalign{}
\endlastfoot
Raw & 1.000 & 99.96\% & 100\% & 100\% \\
Gaussian only & 0.571--0.584 & 54.47--55.49\% & 0--0.30\% & 0.10--0.90\% \\
Adversarial only & 1.000 & 99.89--100\% & 0.10--0.50\% & 0.80--1.40\% \\
Full framework & 1.000 & 99.84--100\% & 0--0.60\% & 0.20--1.20\% \\
\end{longtable}

Across seeds, attack families, and paired-record budgets, the full method reduced aligned linkage from 1,000 raw matches to 0--6 without a disclosed attribute, 0--6 with a known Cardiomegaly label, and 2--12 with a known age group. The corresponding chance rates were 0.10\%, 0.20\%, and 0.40\%. With age filtering, observed linkage sometimes exceeded the conditional chance rate. All reported raw-to-raw controls passed. One residual MLP candidate reached its 300-iteration limit without convergence. With the full method, demographic inference accuracy was 19.68--21.86\% from embeddings alone and 19.60--21.86\% from embeddings plus the clinical label. The label-only baseline was 21.76\% and the majority baseline was 20.58\%. Weak inference from raw embeddings limits conclusions about demographic information removal. Subgroup comparisons used subgroup-informed baselines, and one race subgroup with 13 test patients had insufficient support.

\subsection{HealthLens and cross-benchmark comparison}

In HealthLens, the full method reduced direct linkage from 100\% to 1.52\%, while tumor classification accuracy fell from 50.00\% to 39.53\% (Table~\ref{tab:results-healthlens}). The anchor-based membership scores separated the evaluation cohorts almost perfectly.

\begin{longtable}[]{@{}lrrrr@{}}
\caption{HealthLens utility, direct record linkage, and anchor-based membership inference.}\label{tab:results-healthlens}\\
\toprule\noalign{}
Condition & Accuracy & Macro F1 & Exact linkage & Membership AUC \\
\midrule\noalign{}
\endfirsthead
\toprule\noalign{}
Condition & Accuracy & Macro F1 & Exact linkage & Membership AUC \\
\midrule\noalign{}
\endhead
\botrule\noalign{}
\endlastfoot
Raw & 0.5000 & 0.3529 & 100\% & 1.0000 \\
Gaussian only & 0.3837 & 0.3587 & 1.01\% & 1.0000 \\
Adversarial only & 0.4884 & 0.3281 & 0.51\% & $\approx 1.0000$ \\
Full framework & 0.3953 & 0.3833 & 1.52\% & 1.0000 \\
\end{longtable}

The full framework reduced record linkage across all three benchmarks (Table~\ref{tab:results-cross-benchmark}). MovieLens--Adult retained ranking utility, and CardioLens retained the supplied Cardiomegaly label at the largest training size (30,852 patients). With age group known, CardioLens still reduced aligned linkage by 98.8--99.8\%. In HealthLens, lower linkage came with lower tumor-classification accuracy. The two clinical studies used different cohorts, representations, task targets, and evaluation protocols, so their utility outcomes cannot be attributed to training size alone.

\begin{longtable}[]{@{}
  >{\raggedright\arraybackslash}p{(\linewidth - 6\tabcolsep) * \real{0.20}}
  >{\raggedright\arraybackslash}p{(\linewidth - 6\tabcolsep) * \real{0.28}}
  >{\raggedright\arraybackslash}p{(\linewidth - 6\tabcolsep) * \real{0.34}}
  >{\raggedright\arraybackslash}p{(\linewidth - 6\tabcolsep) * \real{0.18}}@{}}
\caption{Cross-domain comparison of raw embeddings and the full sanitization framework. Relative reductions are calculated within each benchmark under its own linkage protocol.}\label{tab:results-cross-benchmark}\\
\toprule
Benchmark & Task utility (raw to full) & Record linkage (raw to full) & Relative reduction in linkage \\
\midrule
\endfirsthead
\toprule
Benchmark & Task utility (raw to full) & Record linkage (raw to full) & Relative reduction in linkage \\
\midrule
\endhead
\botrule
\endlastfoot
MovieLens--Adult & NDCG@3: \textbf{0.732367 to 0.732367} &
Ridge-aligned: 1,346 to 2 matches among 1,500 users & \textbf{99.85\%} \\
CardioLens & Cardiomegaly label retention (balanced accuracy): \textbf{99.96\% to 99.84--100\%} &
Aligned, without auxiliary attributes: 1,000 to 0--6 matches among 1,000 patients & \textbf{99.4--100\%} \\
HealthLens & Tumor classification accuracy: 50.00\% to 39.53\% &
Direct: 100\% to 1.52\% & \textbf{98.48\%} \\
\end{longtable}

\section{Discussion}\label{sec:discussion}

We transform embeddings from a frozen encoder with a projector trained to retain task-relevant information and reduce sensitive-attribute predictability. The full configuration applies Gaussian perturbation and semantic \(k\)-nearest-neighbor smoothing to the projected embeddings. In CardioLens, we select a configuration by screening for task utility on validation data and ranking eligible settings by their worst observed linkage advantage over chance. Across the three benchmarks, the full configuration reduced record linkage. It preserved ranking utility in MovieLens--Adult and retained the supplied Cardiomegaly label in CardioLens. HealthLens provided an exploratory starting point for the clinical evaluation: the full configuration sharply reduced direct linkage, with a measurable cost to tumor-classification accuracy (Table~\ref{tab:results-cross-benchmark}).

\subsection{Sanitization components and configuration selection}
\label{sec:rev-label}

The fixed Gaussian-only setting reduced linkage but fell short of the CardioLens utility requirement. Its test balanced accuracy was 54.47--55.49\%, below the 90\% utility floor used in validation. The selected full-framework settings combined low residual linkage with 99.84--100\% balanced accuracy across all three runs at the largest training size. Projection alone also retained the supplied Cardiomegaly label and accounted for most of the linkage reduction in MovieLens--Adult. The incremental effect of adding perturbation and smoothing varied by attack. The full method used validation-based selection, while Gaussian-only used a fixed noise level, so the comparison concerns the settings evaluated.

The HealthLens ablation shows why it is useful to compare configurations in a new domain. The full framework sharply reduced direct linkage, but tumor-classification accuracy fell from 50.00\% to 39.53\%. Projection alone achieved 48.84\% accuracy and 0.51\% direct linkage, giving a better observed combination on these two metrics than the full framework. These findings motivate comparing simpler configurations and specifying utility requirements before selecting a setting. The cohort, representation, task target, and evaluation protocol also differ between HealthLens and CardioLens, so their utility outcomes cannot be attributed to training size alone.

The practical value of the framework is that it makes the utility requirement explicit before a configuration is selected for release. CardioLens illustrates this procedure across training sizes and seeds. The utility criteria determine which settings qualify on validation data, and the linkage score ranks those settings by their worst observed advantage over chance across the validation scenarios. Held-out utility and linkage then provide evidence about the selected setting. In the nested training subsets, none of the full-method settings qualified at 1,000 training patients, and eligibility was more consistent at larger sizes. When no evaluated setting qualifies, the result tells the analyst that the tested choices did not meet the stated utility requirements.

\subsection{Residual disclosure under the evaluated attacks}
\label{sec:rev-clustered}

The CardioLens raw-to-raw controls recovered all 1,000 gallery matches before sanitization. This gives a reference point for the low residual match counts under ridge and residual-MLP alignment after sanitization. When age group was known, the attacker searched a smaller gallery. Both the chance match rate and the observed match counts increased, and some observed counts exceeded conditional chance. This is why residual linkage is best interpreted against the chance rate for the information actually available to the attacker.

Attribute and membership inference provide separate evidence. In MovieLens--Adult, the tested demographic classifiers on raw embeddings scored below the majority baseline. In CardioLens, demographic accuracy for the tested models using sanitized embeddings and the clinical label was close to the label-only baseline. These comparisons describe what the evaluated models could predict. The MovieLens--Adult loss-based membership results provided no evidence of improved protection, and HealthLens used a different, anchor-based test that continued to separate the cohorts. The 1,000-patient CardioLens evaluation did not include membership testing.

\subsection{Limitations and future work}
\label{sec:rev-limits}

The results characterize empirical linkage risk under the evaluated alignment and disclosure scenarios. CardioLens galleries contain one record per patient, and each disclosure scenario uses one known attribute. The held-out CardioLens cohort had been inspected in prior work, and the three seeds capture algorithmic variation on common cohorts. Some subgroups have limited support. The demographic associations in MovieLens--Adult and the patient and context attributes in HealthLens were constructed synthetically, which shapes the interpretation of sensitive-attribute inference in those benchmarks.

Future work can extend the framework to larger and more diverse cohorts and to other domains, such as document retrieval and longitudinal clinical records. Within each domain, controlled training-size sweeps on fixed evaluation cohorts would help establish how much data are needed for candidate settings to meet task-specific utility requirements. Independent cohorts and multi-record galleries would extend the evaluation to new populations and repeated observations, while scenarios with several auxiliary attributes and alignment pairs drawn from independent cohorts would broaden the assessment of residual linkage.

For each new domain, the analyst would specify the utility measures, minimum acceptable performance, and privacy scenarios relevant to the intended release. Comparing projection alone, tuned perturbation, and the full configuration under the same validation criteria would show when additional transformations improve the privacy--utility trade-off. Reporting eligibility, validation linkage scores, and held-out outcomes across data sizes would make the release decision easier to assess and reproduce.

\section{Conclusion}\label{sec:conclusion}

This study developed and evaluated an end-to-end framework for releasing record embeddings that retain the information required for a specified downstream task while reducing record linkage. The framework encodes records with a frozen transformer, applies an adversarial projector trained to preserve task-relevant signal while suppressing sensitive-attribute predictability, and optionally adds Gaussian perturbation and semantic $k$-nearest-neighbor smoothing. Comparing raw embeddings, Gaussian perturbation alone, adversarial projection alone, and the combined pipeline clarifies how the achievable privacy--utility trade-off depends on the task, the data regime, and the auxiliary information available to an attacker.

A central methodological contribution is linking embedding sanitization to a utility-constrained selection rule for release decisions. Rather than selecting sanitization parameters ad hoc, the analyst specifies task-utility thresholds, candidate configurations, and linkage threat scenarios. The framework first screens candidates against validation utility requirements and then ranks qualifying configurations by their worst observed normalized linkage advantage over the conditional chance rate, explicitly accounting for how disclosed auxiliary attributes narrow the reference gallery. Held-out evaluation then informs the final release decision, and when no candidate satisfies the utility threshold, the framework explicitly reports that no configuration qualifies.

Across the evaluated recommendation and clinical benchmarks, task-aware sanitization substantially reduced record linkage while preserving far more downstream utility than fixed Gaussian perturbation alone. Adversarial projection drove most of the reduction, while the incremental benefit of post-projection perturbation and neighbor smoothing varied with the attack scenario. At the same time, the small-cohort and training-size analyses underscore why explicit utility screening is essential: when training data are limited, sanitization can impose a measurable utility cost or leave no qualifying configuration, highlighting the need to treat utility qualification as a prerequisite to release.

Taken together, the framework provides practitioners with a structured procedure to determine which configurations preserve the task signal they require, how much linkage risk remains under specified disclosure conditions, and whether any tested setting is suitable for release. Future work can apply this procedure to larger independent cohorts, additional application domains, and broader privacy threat models with domain-specific utility and linkage criteria.

\backmatter

\bmhead{Acknowledgements}

The work presented was partially supported by the University of Piraeus Research Center.

\section*{Declarations}

\begin{itemize}
\item \textbf{Funding:} The work presented was partially supported by the University of Piraeus Research Center.
\item \textbf{Conflict of interest/Competing interests:} The authors declare that they have no competing interests.
\item \textbf{Ethics approval and consent to participate:} Not applicable. This study uses publicly available and previously de-identified secondary datasets.
\item \textbf{Consent for publication:} Not applicable.
\item \textbf{Data availability:} Partially included benchmark subsets prepared in their research-adjusted format are publicly archived on Zenodo at \url{https://doi.org/10.5281/zenodo.25749800}~\cite{panagoulias2026zenodo}. The complete original source datasets remain available from their respective providers under their original terms of use: MovieLens~\cite{Harperetal2015,MovieLensWebsite}, UCI Adult~\cite{adult_2}, the Wisconsin Diagnostic Breast Cancer dataset~\cite{breast_cancer_wisconsin_(diagnostic)_17}, CheXpert and VisualCheXbert~\cite{chexpertDataset}, CheXmask~\cite{chexmaskDataset2025,gaggion2024chexmask}, and the CheXpert demographic metadata~\cite{chexpertDemoData}.
\item \textbf{Materials availability:} Not applicable.
\item \textbf{Code availability:} The supplementary source code, experiment configurations, and evaluation scripts supporting the findings of this study are publicly archived on Zenodo at \url{https://doi.org/10.5281/zenodo.25749800}~\cite{panagoulias2026zenodo}.
\item \textbf{Author contribution:} \textbf{Dimitrios P. Panagoulias}, \textbf{Evangelia-Aikaterini Tsichrintzi}, and \textbf{Ioannis Bargiotas}: Software, Writing -- original draft, Writing -- review \& editing. \textbf{Stamatios Theocharis}: Validation, Writing -- review \& editing. \textbf{Evangelos Sakkopoulos}: Writing -- original draft, Writing -- review \& editing. All authors read and approved the final manuscript.
\end{itemize}

\begin{appendices}

\section{Dataset profiles}
\label{app:dataset-profiles}

Table~\ref{tab:appendix-dataset-profiles} reports source dataset characteristics. Table~\ref{tab:sensitive-target-profiles} gives the sensitive targets and descriptive group counts.

\begin{longtable}[]{@{}
  >{\raggedright\arraybackslash}p{(\linewidth - 4\tabcolsep) * \real{0.3333}}
  >{\raggedright\arraybackslash}p{(\linewidth - 4\tabcolsep) * \real{0.3333}}
  >{\raggedright\arraybackslash}p{(\linewidth - 4\tabcolsep) * \real{0.3333}}@{}}
\caption{Source dataset characteristics and their role in the benchmarks.}\label{tab:appendix-dataset-profiles}\\
\toprule\noalign{}
\begin{minipage}[b]{\linewidth}\raggedright
Dataset
\end{minipage} & \begin{minipage}[b]{\linewidth}\raggedright
Source data profile
\end{minipage} & \begin{minipage}[b]{\linewidth}\raggedright
Relevance to the experiment
\end{minipage} \\
\midrule\noalign{}
\endfirsthead
\toprule\noalign{}
\begin{minipage}[b]{\linewidth}\raggedright
Dataset
\end{minipage} & \begin{minipage}[b]{\linewidth}\raggedright
Source data profile
\end{minipage} & \begin{minipage}[b]{\linewidth}\raggedright
Relevance to the experiment
\end{minipage} \\
\midrule\noalign{}
\endhead
\botrule\noalign{}
\endlastfoot
MovieLens--Adult & MovieLens 32M~\cite{Harperetal2015,MovieLensWebsite} contains 32,000,204 ratings and
2,000,072 tag applications across 87,585 movies from 200,948 users. In the constructed benchmark, approximately 49.8\% of interactions meet the positive-preference threshold (rating \(\geq 4\)). & Observed ratings are paired with synthetic demographic profiles. \\
HealthLens & The dataset contains 569 records and 30 clinical features,
with 212 malignant (37.3\%) and 357 benign (62.7\%) cases. The source
audit found no missing values and verified that the clinical feature
values matched the original dataset. The synthetic metadata cover ages
17--82, five race categories, and 26 identity groups, with all records
coded female. & Demographic variation comes from synthetic context. \\
CardioLens cohort & In the source label profile,
VisualCheXbert produced 109,642 positive and 77,983 negative
Cardiomegaly observations across 187,625 images. & Counts describe the source images before filtering. \\
\end{longtable}

In the source demographic profile for the CardioLens cohort, gender was known for 64,421
patients, age group for 64,422, race for 56,983, and ethnicity for
54,994. The most common category accounted for 55.5\% of patients with
known gender and 36.8\% of those with known age group. These are
marginal distributions from the source profile. The joint age--gender
inference task uses the training-defined group mapping and its own
majority baseline \cite{panagoulias2026zenodo}.

\begin{table}[htbp]
\centering
\small
\caption{Sensitive targets and descriptive group support.}
\label{tab:sensitive-target-profiles}
\begin{tabularx}{\linewidth}{@{}p{0.18\linewidth}XX@{}}
\toprule
Dataset & Sensitive target & Groups and descriptive support \\
\midrule
MovieLens--Adult & Age, income, and education bands from synthetic profiles & 43 classes in the evaluated configuration. In dataset profiling, the group aged 25--34 with income at most \$50,000 and some college or an associate degree accounted for 22,456 of 300,000 interactions (7.49\%). \\
HealthLens & Income, education, and work-hours categories from synthetic patient context & Eight groups across 569 records. The pooled rare group had 127 records (22.3\%). The largest named group had 109 (19.2\%) and combined income at most \$50,000, some college or an associate degree, and standard full-time hours. \\
CardioLens & Age band and gender from linked patient metadata & Eight classes under the final training-defined mapping used in the clinical follow-up. \\
\botrule
\end{tabularx}
\end{table}

\section{Clinical follow-up by training size and seed}
\label{app:clinical-runs}

\begin{table}[htbp]
\centering
\small
\caption{Clinical follow-up by training size and seed. For runs that failed validation, the ranges cover all six candidates. The required ROC AUC and balanced accuracy were 0.9891 and 0.9783 at 1,000 patients and 0.9900 and 0.9893 at 5,000 patients (seed 44).}
\label{tab:clinical-seeds}
\begin{tabular}{rrlccr}
\toprule
Training patients & Seed & Passed validation & Validation AUC & Validation BA & Test BA \\
\midrule
1,000 & 42 & No & 0.4953--0.5093 & 0.5060--0.5135 & -- \\
1,000 & 43 & No & 0.5834--0.9246 & 0.5587--0.8475 & -- \\
1,000 & 44 & No & 0.5072--0.7738 & 0.5128--0.7073 & -- \\
5,000 & 42 & Yes & -- & -- & 99.9552\% \\
5,000 & 43 & Yes & -- & -- & 99.9776\% \\
5,000 & 44 & No & 0.5165--0.5569 & 0.5154--0.5425 & -- \\
10,000 & 42 & Yes & -- & -- & 99.9552\% \\
10,000 & 43 & Yes & -- & -- & 99.9104\% \\
10,000 & 44 & Yes & -- & -- & 99.9552\% \\
30,852 & 42 & Yes & -- & -- & 100.0000\% \\
30,852 & 43 & Yes & -- & -- & 99.9776\% \\
30,852 & 44 & Yes & -- & -- & 99.8431\% \\
\botrule
\end{tabular}
\footnotetext{BA denotes balanced accuracy. Dashes indicate values omitted or unavailable under the reporting scheme.}
\end{table}
Table~\ref{tab:clinical-seeds} gives the seed-level results behind the CardioLens eligibility summary. Table~\ref{tab:cardiolens-selection} documents the validation settings selected in the eight qualifying runs. All six candidates met the utility requirements in each of these runs, and none qualified in the four remaining runs (Table~\ref{tab:clinical-seeds}). Every selected setting achieved a validation ROC AUC of 1.000 and balanced accuracy of 100.00\% at the reported precision. The linkage score is the worst normalized advantage over chance on the 1,000-patient validation gallery, with lower values preferred (Eq.~\ref{eq:chance-and-advantage}). The selected settings were ranked using up to 2,000 training pairs, and all eight used the full budget for alignment \cite{panagoulias2026zenodo}.

\begin{table}[htbp]
\centering
\small
\caption{Selected CardioLens configurations, minimum required validation utility, and validation linkage scores.}
\label{tab:cardiolens-selection}
\begin{tabular}{rrrrrrr}
\toprule
& & \multicolumn{2}{c}{Selected setting} & \multicolumn{2}{c}{Required validation utility} & \\
\cmidrule(lr){3-4}\cmidrule(lr){5-6}
Training patients & Seed & \(\sigma\) & \(\alpha\) & ROC AUC & Balanced accuracy & Linkage score \\
\midrule
5,000 & 42 & 0.010 & 0.10 & 0.989998 & 98.9322\% & 0.004016 \\
5,000 & 43 & 0.005 & 0.10 & 0.989998 & 98.9322\% & 0.005020 \\
10,000 & 42 & 0.020 & 0.25 & 0.990000 & 99.0000\% & 0.004016 \\
10,000 & 43 & 0.010 & 0.10 & 0.990000 & 99.0000\% & 0.002008 \\
10,000 & 44 & 0.005 & 0.10 & 0.990000 & 99.0000\% & 0.004016 \\
30,852 & 42 & 0.020 & 0.10 & 0.990000 & 99.0000\% & 0.001004 \\
30,852 & 43 & 0.005 & 0.10 & 0.990000 & 99.0000\% & 0.004016 \\
30,852 & 44 & 0.005 & 0.10 & 0.990000 & 99.0000\% & 0.004016 \\
\botrule
\end{tabular}
\end{table}

\section{Implementation and evaluation details}
\label{app:implementation-details}

The projector was trained with Adam at a learning rate of 0.001 for ten epochs. The MovieLens--Adult batch size was the smaller of 64 and the number of training records, the HealthLens batch size was 64, and the CardioLens batch size was 128. For CardioLens alignment, ridge regularization was selected from 0.0001, 0.01, and 1. The residual MLP also varied hidden width between 64 and 128 and used at most 64 residual principal components. Scaling, PCA, and residual standardization were fitted on the paired training records. The MLP used early stopping within those pairs and a limit of 300 iterations. Ridge regression used a double-precision SVD solver. The MLP correction can be inactive if the ridge residual is negligible. In MovieLens--Adult, 46.4\% of evaluated users had one candidate interaction and 32.3\% had at least three. Versioned manifests and checkpoint metadata record the identifiers, configuration, provenance, seed, and checksums needed to verify that cached embeddings match the evaluation records and to reuse fitted sanitizers. Encoder and sanitizer operations use CUDA, while scikit-learn models use the CPU with BLAS limited to four threads \cite{panagoulias2026zenodo}.

\end{appendices}

\bibliography{ref4}

\end{document}